\documentclass[letterpaper, 10 pt, conference]{ieeeconf}
\IEEEoverridecommandlockouts
\usepackage{amsmath,amssymb}
\usepackage{iftex}
\ifXeTeX\usepackage{fontspec}\fi
\usepackage{graphicx}
\usepackage{booktabs,tabularx}
\usepackage{xcolor}
\usepackage[hidelinks,pdfauthor={Shahriar M. Sakib and Khandaker Nusaiba Hafiz},pdfcreator={},pdfproducer={}]{hyperref}
\usepackage{cite}
\graphicspath{{figures/}}

\title{\LARGE \bf Beyond Per-Step Accuracy: Diagnosing and Reducing Structured Pseudo-Label Errors in Label-Efficient Robot Visual Imitation}

\author{Shahriar M. Sakib and Khandaker Nusaiba Hafiz%
\thanks{S. M. Sakib and K. N. Hafiz are with the University of California, Riverside, Riverside, CA 92521, USA
(e-mail: ssaki004@ucr.edu; nusaiba.hafiz@email.ucr.edu). Corresponding author: S. M. Sakib.}%
\thanks{This work has been submitted to the IEEE for possible publication. Copyright may be transferred without
notice, after which this version may no longer be accessible.}}

\begin{document}
\maketitle
\thispagestyle{empty}
\pagestyle{empty}

\begin{abstract}
In label-efficient imitation learning, an inverse dynamics model (IDM) trained on a few action-labelled demonstrations generates pseudo-action labels for action-free ones. Such labels are usually judged by per-step accuracy, which can mislead. On simulated ManiSkill PickCube with 100 labelled and 900 action-free demonstrations, IDM labels reach a per-step $R^2$ of 0.86--0.89, yet an ACT policy trained on them succeeds in 24\% of episodes, against 96\% with ground-truth actions. Controlled experiments show that random action errors barely affect success (94\%), whereas temporally correlated errors and systematic shrinkage degrade it (49\% and 25\%). Across 33 PickCube label sets, ten-step accumulated error tracks success far better than per-step $R^2$ (Spearman $\rho = -0.86$ versus $+0.56$), though on PullCube far larger accumulated error is tolerated. We therefore propose position-anchored pseudo-labelling, which fuses image-based gripper positions with IDM predictions by Kalman smoothing, raising PickCube success to 76\% and keeping its advantage with 50 and 25 labelled demonstrations. All 23 predictions written beforehand are reported; temporal error structure matters in pseudo-label evaluation.
\end{abstract}

\section{Introduction}\label{sec:intro}
Robot demonstrations with recorded actions are expensive; video of the same behaviour, without actions, is comparatively inexpensive to collect. A common way to use such video is to train an inverse dynamics model (IDM) on the few
demonstrations that carry actions, use it to label the rest, and train the policy on all of
them~\cite{torabi2018bco,baker2022vpt,morin2026sample}. The labels are usually judged by how well they match the true actions step by step.

\begin{figure*}[t]
\centering
\includegraphics[width=\textwidth]{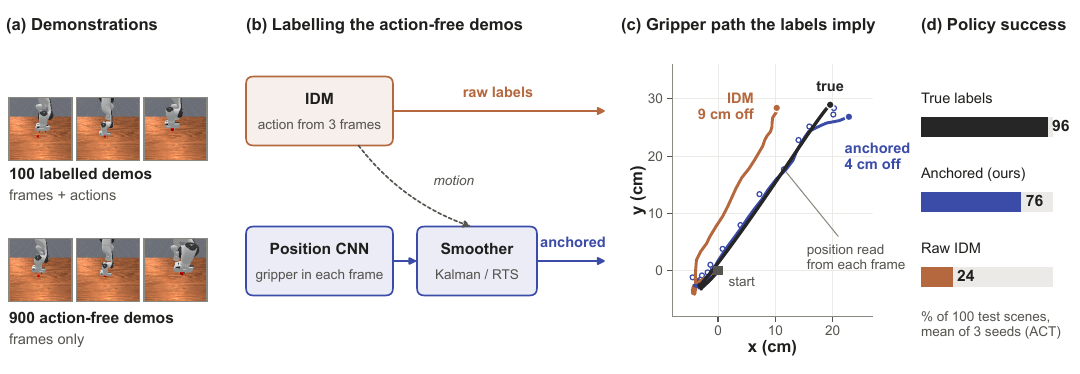}
\caption{Overview. (a) 100 labelled demonstrations (frames and actions) and 900 action-free demonstrations (frames
only). (b) Raw labels come from an inverse dynamics model (IDM) that predicts each action from three consecutive
frames; anchored labels fuse the IDM's motion with the gripper position a CNN reads from each frame (Kalman / RTS
smoother). (c) The path each label set commands on one action-free demonstration, seen from above (nominal 10~cm
per action unit): small per-step IDM errors add up to a 9~cm miss, while the anchored path ends 4~cm from the true
one (the seed-0 label files the policies were trained on). (d) Success of the ACT policy trained on each label set, 100 test scenes, mean of three seeds.}
\label{fig:method}
\end{figure*}

We find that this judgement can be misleading. On the ManiSkill~3 \texttt{PickCube} task~\cite{tao2024maniskill3},
with 100 of 1{,}000 demonstrations labelled and the other 900 labelled by a well-trained IDM, the labels reach a
per-step $R^2$ of 0.86--0.89 on the $x, y, z$ actions, yet an Action Chunking Transformer (ACT)~\cite{zhao2023act}
trained on them succeeds in 24 of 100 test episodes (mean of three seeds), against 96 with the true actions
(Fig.~\ref{fig:method}). The policies usually grasp and lift the cube but rarely bring it to the goal.

Controlled label errors show that what matters is the structure of the error over time: errors that persist or
consistently shrink the motion accumulate in the displacement the labels command, while independent errors largely
average out. The IDM's errors are both persistent and shrunk, so we anchor the labels to the images: a
small network reads the gripper position from each frame, and a Kalman smoother fuses it with the IDM's motion.
Our contributions are:
\begin{enumerate}
\item \emph{Performance gap.} IDM pseudo-labels with high per-step accuracy give 24 against 96
(Section~\ref{sec:gap}).
\item \emph{Error structure.} Persistent or shrinking errors degrade policy performance, while random errors at the level we tested do not: 49
and 25 against 94, although the random and persistent errors have the same per-step $R^2$ and the shrunk actions a
higher one (Section~\ref{sec:structure}).
\item \emph{Evaluation measure.} Across 33 label sets on one task, the error accumulated over 10 steps ranks label sets by the
success they produce (Spearman $\rho = -0.86$), far better than per-step $R^2$ ($\rho = +0.56$). The ranking was shown within PickCube; the tolerated level differs between tasks (Sections~\ref{sec:accumulation}, \ref{sec:scope}).
\item \emph{Mitigation.} Image-anchored labels raise success from 24 to 76 and stay ahead with 50 and 25 labelled
demonstrations (Section~\ref{sec:anchoring}).
\end{enumerate}
We wrote a numerical prediction before each experiment after the first observations; Table~\ref{tab:predictions}
lists all 23 with their outcomes. On a second task, \texttt{PullCube}, raw IDM labels already match true labels: the
tolerated error is task-dependent (Section~\ref{sec:scope}).

\section{Related Work}\label{sec:related}
\textbf{Learning from action-free demonstrations.} Behavioral cloning from observation~\cite{torabi2018bco} learns an
inverse dynamics model from the agent's own experience and uses it to infer the expert's actions; Video PreTraining
(VPT)~\cite{baker2022vpt} trains an IDM on a small labelled set and labels a large collection of online video. Morin
et al.~\cite{morin2026sample} study the sample efficiency of this IDM labelling for semi-supervised imitation, and
Sch\"afer et al.~\cite{schafer2026pidm} analyse when predictive inverse dynamics outperforms behavior cloning. Latent
action models~\cite{schmidt2024lapo,ye2024lapa,liang2026clam} avoid inferring executable actions directly and learn
latent actions from video instead. We keep direct IDM labelling and ask which properties of the inferred actions,
beyond per-step accuracy, decide how well a fixed policy trained on them performs.

\textbf{Errors in demonstrations.} Small policy errors compound over time, which motivates data
aggregation~\cite{ross2011dagger} and the action chunking of ACT~\cite{zhao2023act}. Swamy et
al.~\cite{swamy2022causal} show that noise affecting several time steps of the recorded data creates spurious
correlations between states and actions, and Liu et al.~\cite{liu2022robust} make imitation robust to corrupted
demonstrations with a median-of-means objective. In offline imitation, the training objective and task success can
also disagree, which makes checkpoint selection matter~\cite{mandlekar2022robomimic}. Here the errors come from the
labeller, not the expert: with observations and policy fixed, we compare independent, persistent and shrinking errors added to the true actions and relate accumulated error to closed-loop success.

\textbf{Motion from images.} Dense correspondences~\cite{ko2023avdc} and predicted point
tracks~\cite{bharadhwaj2024track2act} recover robot motion from video, and RoboCurate~\cite{kim2026robocurate} checks
IDM-inferred actions for generated videos by replaying them in a simulator and comparing the motion. We use a simpler
image cue, the gripper position read from each frame, and fuse it with the IDM's motion through a standard Kalman
filter and Rauch--Tung--Striebel smoother~\cite{kalman1960,rauch1965}. The estimator is not new; we use it to build
training labels.

\begin{figure*}[t]
\centering
\vspace*{4pt}\includegraphics[width=0.9\textwidth]{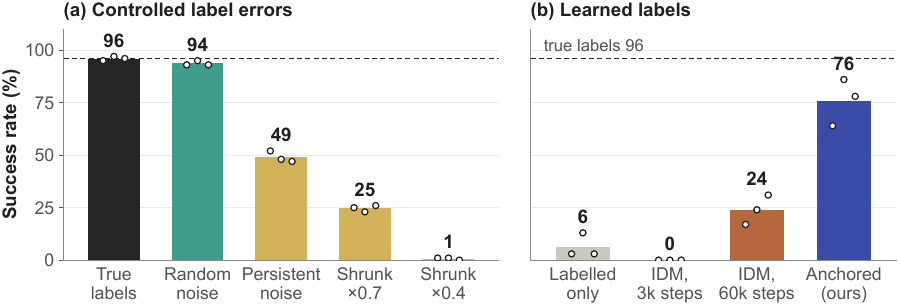}
\caption{Task success on 100 test scenes with $N = 100$ labelled demonstrations plus 900 action-free demonstrations
labelled as shown; bars: mean of three training seeds, dots: seeds. (a) True actions with a known error added:
random per-step noise (step $R^2$ 0.25 on $x, y$), the same noise persisting over time (AR(1), $\rho = 0.9$), or
actions shrunk towards zero. (b) Labels learned from the labelled demonstrations; dashed line: true labels.}
\label{fig:success}
\end{figure*}

\section{Setup and Notation}\label{sec:setup}

\textbf{Task and demonstrations.} We use \texttt{PickCube-v1} from ManiSkill~3~\cite{tao2024maniskill3}: a Panda arm
must grasp a cube and carry it to a goal position within 100 control steps. The policy observes one
$128 \times 128$ RGB image from a fixed camera and the robot's proprioceptive state, and commands end-effector
position offsets with the \texttt{pd\_ee\_delta\_pos} controller: an action $a_t \in [-1,1]^4$ holds a target offset
for $x, y, z$ (1.0 commands 10~cm; the motion executed in one step is smaller and lags the command) and a gripper
command. We use the 1{,}000 motion-planning demonstrations released with the task. Demonstrations 0--99 keep their
actions (the labelled set, $N = 100$); the other 900 keep only their images (the action-free set), so 10\% of the
demonstrations carry action labels.

\textbf{Policy.} Every condition trains the same Action Chunking Transformer (ACT)~\cite{zhao2023act} with a
ResNet-18 image encoder, chunks of 30 actions and temporal ensembling, for 12k iterations (batch 256, learning rate
$10^{-4}$). Only the action labels of the 900 action-free demonstrations change between conditions; the labelled
demonstrations always carry their true actions.

\textbf{Pseudo-labels.} An inverse dynamics model (IDM) $f_\theta$, a four-layer convolutional network, predicts each action from three consecutive frames. It is trained on
the labelled demonstrations for 60k steps with Adam (learning rate $10^{-3}$, batch 64, 1k warm-up steps, then linear
decay), with a mean-squared error on $x, y, z$ and a binary cross-entropy on the gripper:
\begin{equation}
  \hat a_t = f_\theta(o_t, o_{t+1}, o_{t+2}), \qquad e_t = \hat a_t - a_t ,
  \label{eq:idm}
\end{equation}
where the label error $e_t$ is known to us, though not to the labeller, because the action-free demonstrations come
from a labelled dataset. For display only, we draw the path a label sequence commands,
$\hat p_t = p_0 + \kappa \sum_{s<t} \hat a_s$, with the controller's nominal scale $\kappa = 10$~cm per action unit;
all error measures are in action units.

\textbf{Label-quality measures.} On the $x, y, z$ components, averaged over the three axes, we compute the per-step
$R^2$ of $\hat a$ against $a$; the slope $\beta$ of a least-squares fit of $\hat a$ on $a$ (below 1 when the labels
shrink the motion); the lag-1 autocorrelation of $e_t$ (error persistence); and the error accumulated over $h$ steps
(Section~\ref{sec:structure}).

\textbf{Evaluation.} Each policy is evaluated on the same 100 test scenes (fixed seed) in CPU simulation, and we
report success at the end of the episode. Every main condition is trained with three seeds; two policies are
compared on the same scenes with an exact McNemar test on the paired outcomes. We also record how far each episode gets: grasp, stable lift, goal reached. In total
the study trained 88 ACT policies, evaluated on 8{,}800 test episodes. 

\textbf{Predictions.} For every experiment after the first observations, we committed the plan and a numerical
prediction, with the threshold that decides it, to the project repository before running it.\footnote{Code, plans and results:
\url{https://github.com/Shahriarmsakib/robot-visual-imitation-maniskill} (tag \texttt{v1.0-ral-submission})}
Table~\ref{tab:predictions} lists all 23. Two results changed our account rather than confirming it: undoing the
shrinkage lowered success (Section~\ref{sec:structure}), and on \texttt{PullCube} raw IDM labels matched true labels
(Section~\ref{sec:scope}).
\begin{table*}[t]
\centering
\caption{Predictions written before their runs and their outcomes. The 23 predictions are grouped by study
(\#: predictions per row; the full list with thresholds and plan files is in the code repository). Success out of
100 test scenes (CPU, $N = 100$ unless stated); threshold fixed beforehand; paired exact McNemar tests. Outcomes
that went against the prediction in italics. The exploratory label-noise sweep and accumulated-error analysis had
no written prediction and are not listed.}
\label{tab:predictions}
\footnotesize
\setlength{\tabcolsep}{3pt}
\renewcommand{\arraystretch}{1.05}
\begin{tabularx}{\textwidth}{@{}>{\raggedright\arraybackslash}p{2.1cm} >{\raggedright\arraybackslash}X c c >{\raggedright\arraybackslash}p{4.3cm} l@{}}
\toprule
Study & Hypothesis (written before the runs) & \# & Threshold & Observed & Outcome \\
\midrule
\textbf{IDM training}\newline\textcolor{black!55}{3 seeds} & Well-trained IDM labels exceed 25 and the $\times$0.7 shrink, but stay below true labels & 2 & $>$ 25; $<$ 90 & 24--39 (true 95--97); level with $\times$0.7 & Partly supported \\
 & A 6$\times$ costlier IDM recipe is at least as good & 1 & $\ge$ & 27, 29, 39 vs 30, 24, 31 & Inconclusive \\
\midrule
\textbf{Action rescaling}\newline\textcolor{black!55}{1 seed} & Undoing the shrinkage raises success ($\ge$ 80, 45--55 or $\approx$ 30) & 1 & $\ge$ 30 & 10 vs 24 ($p = 0.007$) & \textit{Not supported} \\
\midrule
\textbf{Position anchoring}\newline\textcolor{black!55}{3 seeds} & Anchored labels beat raw IDM labels at every seed, but stay below true labels & 2 & +15; $<$ 90 & 64, 86, 78 vs 17, 24, 31 & Supported \\
 & A better IDM helps inside the labeller & 1 & $\ge$ & mean 76 vs 71; seed 1: 86 vs 87 & Partly supported \\
\midrule
\textbf{Label budget}\newline\textcolor{black!55}{N = 25, 50; 3 seeds} & Anchoring beats raw IDM labels at every N and seed; raw IDM labels collapse at N = 25 & 3 & $\ge$ 15; $<$ 15 & +16.0 and +47.3 (9 of 9 pairs); raw 3.3 & Supported \\
\midrule
\textbf{Labelled demos only}\newline\textcolor{black!55}{N = 25, 50; 3 seeds} & Labelled demos alone stay low, and anchored labels beat them at every N and seed & 2 & $\le$ 10; +10, +30 & means 0.3, 0.0; 6 of 6 & Supported \\
 & Raw IDM labels at least match labelled demos alone & 2 & $\ge$ & N = 50: 10.3 vs 0.0; N = 25: 3.3 vs 0.3 & Supported; N = 25 inconcl. \\
\midrule
\textbf{StackCube}\newline\textcolor{black!55}{1 seed} & The true-label policy is usable (12k and 30k steps), so raw IDM labels can be compared & 3 & $\ge$ 70 & 36 and 15 & \textit{Not supported} \\
\midrule
\textbf{PushCube}\newline\textcolor{black!55}{1 seed} & The true-label policy is usable, and raw IDM labels fall well below it & 2 & $\ge$ 70; $\ge$ 20 & 24; raw IDM 49 ($p = 0.0003$) & \textit{Not supported} \\
\midrule
\textbf{PullCube}\newline\textcolor{black!55}{3 seeds} & The true-label policy is usable & 1 & $\ge$ 70 & 83; mean 78.3 & Supported \\
 & Raw IDM labels: $\ge$ 20 below means the gap carries over, $<$ 10 that it is tolerated & 2 & rule; $<$ 10 & 79 vs 83 ($p = 0.54$); mean 80.3 & Tolerated (no gap) \\
 & Anchored labels no more than 10 below raw IDM labels & 1 & $\le$ 10 & 83.3 vs 80.3 & Supported \\
\bottomrule
\end{tabularx}
\end{table*}

\section{High Per-Step Accuracy Does Not Ensure Policy Success}\label{sec:gap}

Fig.~\ref{fig:success}(b) shows the starting point. With true actions on all 1{,}000 demonstrations, the policy
succeeds in 95, 97 and 96 of 100 scenes (three seeds). The 100 labelled demonstrations alone give 3, 13 and 3. An
IDM trained for 3k steps gives labels that leave the policy at 0, 0 and 0. Trained for 60k steps, the same IDM gives
labels that look accurate by the usual measure, per-step $R^2$ 0.86--0.89 on $x, y, z$, and the policy rises to 17,
24 and 31 (mean 24), against 95--97 with true labels on the same demonstrations (paired $p \le 10^{-18}$ at each
seed). A six times costlier IDM recipe from Morin et al.~\cite{morin2026sample} gives 27, 29 and 39.

\begin{figure}[t]
\centering
\vspace*{4pt}\includegraphics[width=\columnwidth]{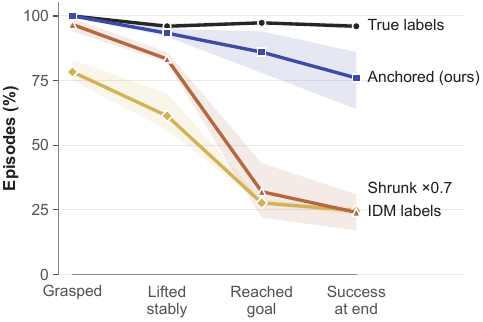}
\caption{Share of the 100 test episodes that reach each stage, mean of three training seeds; band: range over seeds.
IDM labels grasp and lift almost as often as true labels but rarely bring the cube to the goal, the same pattern as
actions shrunk by 0.7.}
\label{fig:stages}
\end{figure}

The failures are not failures to reach or grasp. Averaged over seeds, the policy trained on 60k-IDM labels grasps
the cube in 97 of 100 episodes (true labels: 100) and lifts it stably in 83 (96), but brings it to the goal in only
32 (97) (Fig.~\ref{fig:stages}). The labels support the start of the task but not the carrying move, and their per-step accuracy does not reveal why.

\section{Structured Errors Degrade Policy Performance More Than Random Errors}\label{sec:structure}
\begin{figure*}[t]
\centering
\vspace*{4pt}\includegraphics[width=\textwidth]{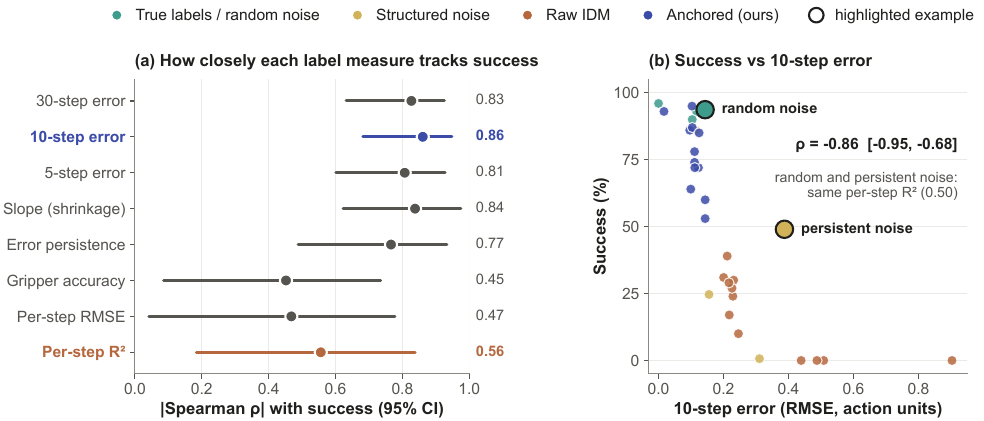}
\caption{Which label-error measure tracks success (exploratory; 33 label sets on the 900 action-free
demonstrations of PickCube, $N = 100$). (a) Each measure ranked by $|\rho|$, the Spearman rank correlation between the
measure and the success of the policy trained on that label set, with 95\% bootstrap intervals; signs folded so that
higher means a stronger association. (b) Success against the error accumulated over 10 steps; highlighted: random and
persistent noise, which have the same per-step $R^2$ but give 94 and 49.}
\label{fig:error_metrics}
\end{figure*}

To find which property of the labels matters, we add errors of known form to the true actions of the 900
action-free demonstrations (Fig.~\ref{fig:success}(a)). Random per-step noise on $x$ and $y$, large enough to cut the
per-step $R^2$ on those axes to 0.25 (0.50 averaged over $x, y, z$), leaves success almost unchanged: 93, 95 and 93, no seed
significantly below true labels. The same noise made persistent over time (AR(1), $\rho = 0.9$), with the same
per-step $R^2$, halves success: 52, 48 and 47 ($p \le 10^{-11}$ against random noise at each seed). Shrinking the
$x, y$ actions by a factor of 0.7, which keeps the per-step $R^2$ at 0.94, higher than either kind of noise, gives 25, 23 and 26; a factor of 0.4 gives
1, 1 and 0. The 60k-IDM labels behave like the shrunk actions, in success (no seed differs significantly from
$\times 0.7$) and in where the episodes fail (Fig.~\ref{fig:stages}): shrunk actions grasp and lift but stop short of
the goal.

Why per-step accuracy misses this follows from how errors add up. The displacement a label sequence commands over
$h$ steps is the sum of its actions, and ACT learns to reproduce such multi-step sequences: it predicts 30-step
chunks and executes a temporally ensembled average of the overlapping chunks. We therefore measure errors in the
commanded displacement, not in the executed motion, which is smaller and lags the command
(Section~\ref{sec:setup}). Define the error accumulated over $h$ steps
\begin{equation}
  E_h(t) = \sum_{s=t}^{t+h-1} e_s .
  \label{eq:drift}
\end{equation}
For stationary errors with variance $\sigma^2$ and autocorrelation $r_k$ at lag $k$,
\begin{equation}
  \mathrm{Var}\,E_h = \sigma^2 \Big(h + 2 \sum_{k=1}^{h-1} (h-k)\, r_k\Big).
  \label{eq:var}
\end{equation}
Independent errors grow as $\sqrt h$; persistent errors grow faster; and a slope $\beta < 1$ adds a systematic
term $(\beta - 1)\sum_s a_s$ that never averages out. The data follow this. Over 10 steps, the error of random noise
grows by a factor of 3.15--3.17 relative to one step ($\sqrt{10} \approx 3.16$); persistent noise grows by 8.5,
shrinkage by 9.9, and the 60k-IDM labels by 8.1--8.4, with a slope of 0.86--0.88 and an error autocorrelation of
0.81--0.84. The IDM's errors are both shrunk and persistent.

Undoing the shrinkage alone does not recover success. Rescaling each axis of the IDM labels so that their spread matches that of the
labelled demonstrations' true actions brings the slope on $x$, the most shrunk axis, to 0.90--1.00, but success falls from 24 to 10 (one seed,
$p = 0.007$), against our prediction. Rescaling also enlarges the persistent errors, so the shrinkage cannot be
corrected apart from the error's structure over time.

\section{Accumulated Error as a Within-Task Indicator of Policy Success}\label{sec:accumulation}
\begin{figure*}[t]
\centering
\includegraphics[width=0.9\textwidth]{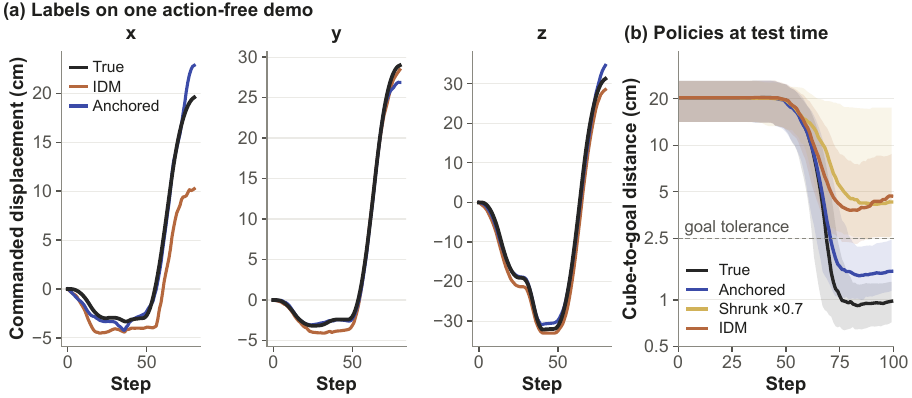}
\caption{(a) Displacement commanded by the labels of one action-free demonstration (cumulative sum of the $x, y, z$
actions, nominal 10~cm per action unit): true, raw IDM and anchored labels (seed 0, the files the policies were
trained on); the demonstration is the one with the median raw-IDM end-point error over the 900. (b) Cube-to-goal
distance during the test episodes, median and interquartile range over 300 episodes (three seeds $\times$ 100
scenes; log scale); dashed: the 2.5~cm goal tolerance.}
\label{fig:trajectories}
\end{figure*}

If accumulation is what matters, a measure of accumulated error should rank label sets by the success they produce
better than per-step accuracy does. We test this, as an exploratory analysis without a written prediction, on all
33 label sets that a PickCube policy was trained on: true labels, the controlled-error sets, and every IDM and
anchored label set (Section~\ref{sec:anchoring}). For each set we compute the measures of Section~\ref{sec:setup}
against the true actions and the root-mean-square of $E_h$ over all windows and demonstrations, and rank-correlate
each with the success of the policy trained on it (mean over the 1--3 seeds that used that file).

Per-step measures are weak indicators (Fig.~\ref{fig:error_metrics}(a)): Spearman $\rho = +0.56$ for per-step
$R^2$ (95\% bootstrap interval $[+0.18, +0.84]$), and lower still for per-step RMSE and gripper accuracy. The 10-step error is the strongest, $\rho = -0.86$
$[-0.95, -0.68]$, with the slope ($+0.84$) and the error persistence ($-0.77$) close behind; the correlation rises
from 1 to 10 steps and levels off by 20, inside the 30-step chunk ACT predicts. Random and persistent noise make the
point in one pair: the same per-step $R^2$ (0.50), success 94 against 49, and 10-step errors of 0.14 against 0.39
(Fig.~\ref{fig:error_metrics}(b)).

Three limits apply. First, no single measure explains every case: shrinkage by 0.7 and random noise at the level of
the position CNN of Section~\ref{sec:anchoring} have nearly the same 10-step error (0.155 and 0.156) but give 25 and
92.5; errors that consistently oppose the motion hurt more than errors of the same size in random directions, which
the slope captures and the 10-step error only partly does. Second, the 33 sets are not independent (shared
demonstrations, related recipes, seeds of one labeller), so the intervals describe these sets rather than a
population. Third, all 33 sets come from one task: the measure ranks label sets within PickCube, and
Section~\ref{sec:scope} shows that the tolerated level differs between tasks.

Fig.~\ref{fig:trajectories} makes the mechanism concrete on one action-free demonstration and at test time.
Policies trained on IDM labels carry the cube most of the way and stop short: their median final distance to the
goal is 4.7~cm, close to that of shrunk true actions (4.3~cm) and outside the 2.5~cm tolerance, against 1.0~cm with
true labels.

\section{Anchoring the Labels to the Images}\label{sec:anchoring}
\begin{figure}[!htb]
\centering
\vspace*{4pt}\includegraphics[width=\columnwidth]{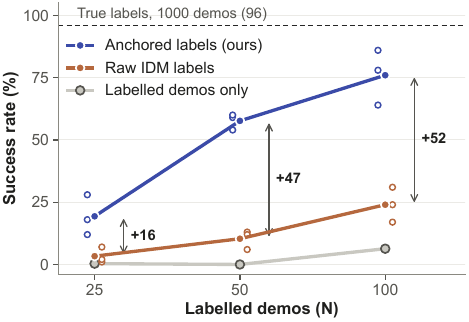}
\caption{Success against the number of labelled demonstrations $N$, each with the same 900 action-free
demonstrations labelled by each method. Lines: mean of three seeds; open dots: seeds; numbers: mean advantage of
anchored over raw IDM labels ($p \le 0.001$ at each of the nine $N$--seed pairs). Grey: the $N$ labelled
demonstrations alone (means 0.3, 0.0, 6.3). Dashed: true labels on all 1{,}000 demonstrations.}
\label{fig:label_budget}
\end{figure}

The IDM's errors persist because nothing ties its labels to where the gripper actually is. The images contain that
information: the gripper is visible in every frame. We therefore anchor the IDM's motion to gripper positions read
from the images (Fig.~\ref{fig:method}(b)).

\textbf{Method.} A small CNN, trained on the labelled demonstrations' recorded gripper positions, reads the gripper
position $y_t$ from each frame. Per axis, a Kalman filter with a Rauch--Tung--Striebel smoother~\cite{kalman1960,
rauch1965} fuses these measurements with the motion that the IDM's actions imply:
\begin{gather}
  p_{t+1} = p_t + M\,[\hat a_t, \hat a_{t-1}, \hat a_{t-2}, 1]^\top + w_t , \label{eq:motion}\\
  y_t = p_t + v_t , \label{eq:meas}
\end{gather}
with $w_t \sim \mathcal N(0, Q)$ and $v_t \sim \mathcal N(0, R)$, where $M$ is a linear map from the current and two previous commands to the displacement (the controller lags its
commands). The smoothed positions $\tilde p_t$ are mapped back to actions through a second linear map $W$ from the
surrounding displacements $\tilde d_t = \tilde p_{t+1} - \tilde p_t$:
\begin{equation}
  \tilde a_t = \mathrm{clip}_{[-1,1]}\big(W\,[\tilde d_{t-1}, \tilde d_t, \tilde d_{t+1}, \tilde d_{t+2}, 1]^\top\big).
  \label{eq:labels}
\end{equation}
The gripper command is taken from the IDM. The IDM (trained as in Section~\ref{sec:setup}) and the position CNN (the IDM's trunk with one input frame;
Adam, learning rate $10^{-3}$, batch 64, 3k steps, mean-squared error) train on 80\% of the labelled demonstrations;
$Q$ and $R$ are the variances of their errors on the other 20\% (standard deviations at seed 0: IDM motion 1.5, 0.7
and 1.2~mm per step, CNN position 6.0, 3.5 and 5.4~mm on $x, y, z$); $M$ and $W$ are ridge regressions on
all labelled demonstrations, from their recorded positions and true actions (fit $R^2$ above 0.99 on every axis). No true
action or recorded position of an action-free demonstration is used. The method is a standard state estimator; the
contribution is to use it to build training labels and to show what it changes in them.

\textbf{What it changes in the labels.} Anchored labels shrink the motion much less (slope 0.95--0.97 against
0.86--0.88 for raw IDM labels) and accumulate half the error over 10 steps (0.10--0.11 against 0.20--0.23 action
units). Their errors still persist from step to step (autocorrelation 0.74--0.77 against 0.81--0.84): anchoring
reduces the structured error rather than removing it.

\textbf{Success.} Anchored labels give 64, 86 and 78 (mean 76), against 17, 24 and 31 for raw IDM labels ($p \le 2
\times 10^{-11}$ at each seed). The policy now brings the cube to the goal in 86 of 100 episodes on average (raw IDM
labels: 32), and its median final distance to the goal is 1.5~cm (Fig.~\ref{fig:trajectories}(b)). A gap to true
labels remains at every seed (95--97; $p \le 0.004$).

\textbf{Fewer labelled demonstrations.} With $N = 50$ and 25 labelled demonstrations
(Fig.~\ref{fig:label_budget}, three seeds each), anchored labels stay ahead of raw IDM labels in all nine paired runs
($p \le 0.001$ each): 57.7 against 10.3 at $N = 50$ and 19.3 against 3.3 at $N = 25$, though both fall as $N$ falls.
The labelled demonstrations alone almost never succeed (0, 0, 0 and 0, 0, 1), so the anchored policies' success
comes from the action-free demonstrations. Below $N = 100$ both
IDMs use LeakyReLU, because the ReLU IDM stopped learning on 25 demonstrations.

\section{Task-Dependent Error Sensitivity}\label{sec:scope}
\textbf{Other tasks.} We tried three. With true labels, \texttt{StackCube} reached only 36 (12k iterations) and
15 (30k), and \texttt{PushCube} 24, too low to measure a labelling gap (one seed each; on PushCube raw IDM labels
scored 49). \texttt{PullCube} gave a usable upper bound. Its demonstrations come
from a reinforcement-learning policy rather than a motion planner, its episodes last 50 steps, and 696 action-free
demonstrations remain after replay. Over three seeds, true labels reach 83, 75 and 77 (mean 78.3) and raw IDM labels
79, 82 and 80 (mean 80.3; per-step $R^2$ 0.91--0.94 on $x, y$ and 0.97 on $z$); no seed differs significantly. By our
prewritten rule, PullCube tolerates the IDM's errors. Anchored labels reach 82, 84 and 84 (mean 83.3), level with
both: anchoring does not reduce success where raw labels already work.

\textbf{PullCube and the accumulated error.} PullCube does not follow from the measure of
Section~\ref{sec:accumulation}. Computed against the true actions (exploratory; true actions rebuilt by replaying the
demonstrations, 671--686 of 696 episodes matched per label file), its raw IDM labels accumulate 0.70--0.83 action
units of error over 10 steps, about three times as much as PickCube's raw IDM labels (0.20--0.23), yet their policies
match true labels. Anchoring halves this error (0.37--0.38) and success changes little (83.3 against 80.3). A level of accumulated error that degrades one task need not degrade another, so the ranking shown on PickCube gives
no threshold across tasks; PullCube shows that the tolerated level is task-dependent. The IDM's errors on PullCube also differ in kind: they are about four times larger per step, because
the reinforcement-learning actions are larger, but relative to that size they grow less over 10 steps (6.4--6.9
against 8.1--8.4 times the one-step error), shrink the motion less (slope 0.95 against 0.87) and persist less
(lag-1 autocorrelation 0.3 against 0.8). Why PullCube tolerates them we have not tested; short episodes (median about
12 steps), commands that saturate at the action limit, a generous target region and the type of demonstrator
(reinforcement-learning policy rather than motion planner) are candidates.

\section{Limitations and Conclusion}\label{sec:conclusion}
\textbf{Limitations and future work.} Our experiments use simulated manipulation, one policy class (ACT) and
end-effector position control. The contrasting results on PickCube and PullCube indicate that the tolerance to
accumulated pseudo-label error is task-dependent; the candidate factors of Section~\ref{sec:scope} are untested.
Extending the analysis to more tasks, policy architectures and physical robots would help establish more general
criteria for label quality. Anchoring relies on a visible gripper and on recorded positions for the labelled
demonstrations, and it reduces the structured error rather than removing it. Future work could explore other visual
motion cues and inverse dynamics objectives that penalise the error accumulated over several steps.

\textbf{Conclusion.} Per-step accuracy is an incomplete guide to the value of pseudo-labels for visual imitation.
What matters is how label errors accumulate over time: in our experiments, errors that persist or shrink the motion
degraded policy performance, while random errors with the same per-step $R^2$ as the persistent ones did not. Within a task, the error
accumulated over 10 steps ranks label sets by the success they produce, and anchoring the labels to what the images
show halves it and raises success from 24 to 76. We suggest that work on pseudo-labelling report accumulated error
alongside per-step accuracy.

\section*{Acknowledgment}
Generative AI tools (Claude, Anthropic; ChatGPT, OpenAI) were used to assist with code development and debugging,
literature search, proofreading, and improving the readability of the manuscript. All references were checked against
their original sources. The authors reviewed all AI-assisted content and take full
responsibility for the scientific findings, interpretations, and final manuscript.

\bibliographystyle{IEEEtran}
\bibliography{refs}
\end{document}